\makeatletter\def\input@path{{arxiv_preprint_20261204/}}\makeatother
\newcommand{\CLASSINPUTinnersidemargin}{1.03in}
\newcommand{\CLASSINPUToutersidemargin}{1.03in}
\newcommand{\CLASSINPUTtoptextmargin}{1.03in}
\newcommand{\CLASSINPUTbottomtextmargin}{1.03in}
\documentclass[conference,letterpaper,10pt]{IEEEtran}
\usepackage[T1]{fontenc}
\usepackage{cite}
\usepackage{graphicx,booktabs,tabularx,array,amsmath,amssymb,xcolor,microtype,enumitem}
\graphicspath{{arxiv_preprint_20261204/}}
\usepackage{placeins,cuted,balance}
\usepackage{xurl}
\definecolor{reportblue}{HTML}{235B7C}
\usepackage[hidelinks]{hyperref}
\hypersetup{pdftitle={Can Decision Models Authorize Actions Safely When Visual Relations Change?},pdfauthor={Yaoshuai Ma, Jingxiang Meng, Yash Bhardwaj},pdfsubject={Visual safety authorization benchmark}}

\newcommand{\permit}{\texttt{PERMIT}}
\newcommand{\block}{\texttt{BLOCK}}
\setlist{nosep,leftmargin=*}

\title{Can Decision Models Authorize Actions Safely\\When Visual Relations Change?}
\IEEEoverridecommandlockouts
\author{\IEEEauthorblockN{Yaoshuai Ma, Jingxiang Meng\textsuperscript{*}, and Yash Bhardwaj}
\thanks{\raggedright Yaoshuai Ma, Southern University of Science and Technology (\texttt{yma97475@gmail.com}).\par
Jingxiang Meng, Affirm (\texttt{wyatt.meng@affirm.com}).\par
Yash Bhardwaj, Independent Researcher (\texttt{yashbhardwaj.1912@gmail.com}).\par
Yaoshuai Ma and Jingxiang Meng are co-first authors.\par
\textsuperscript{*}Jingxiang Meng is the corresponding author.\par
\smallskip
This work has been submitted to the IEEE for possible publication. Copyright may be transferred without notice, after which this version may no longer be accessible.\par}}
\date{}
\begin{document}
\maketitle
\thispagestyle{plain}
\begin{abstract}
Decision models providing low-cost structured judgments are increasingly important, while authorization may rely on interface screenshots or status displays. Visual relations, such as which station's legend governs a signal, determine which evidence applies and whether safety conditions hold. Yet existing evaluations rarely test whether models correctly change or maintain decisions under joint constraints as relations shift. We test ten configurations on 576 held-out pairs across eight templates covering event order, spatial relations, information access, and applicable rules using images and factual descriptions. On images, Jev 1.14 switched to approval after sufficient repair in 7 of 12 selected groups, yet did so after the same repair with another requirement unmet in 5 of those 7. GPT-6.1 Sol solved more pairs than four decision API configurations in both formats at higher estimated cost. Combining predicted facts introduced unsafe approvals, while verified facts corrected errors and introduced false blocks.
\end{abstract}

\begin{figure*}[!t]
\centering
\includegraphics[width=\textwidth]{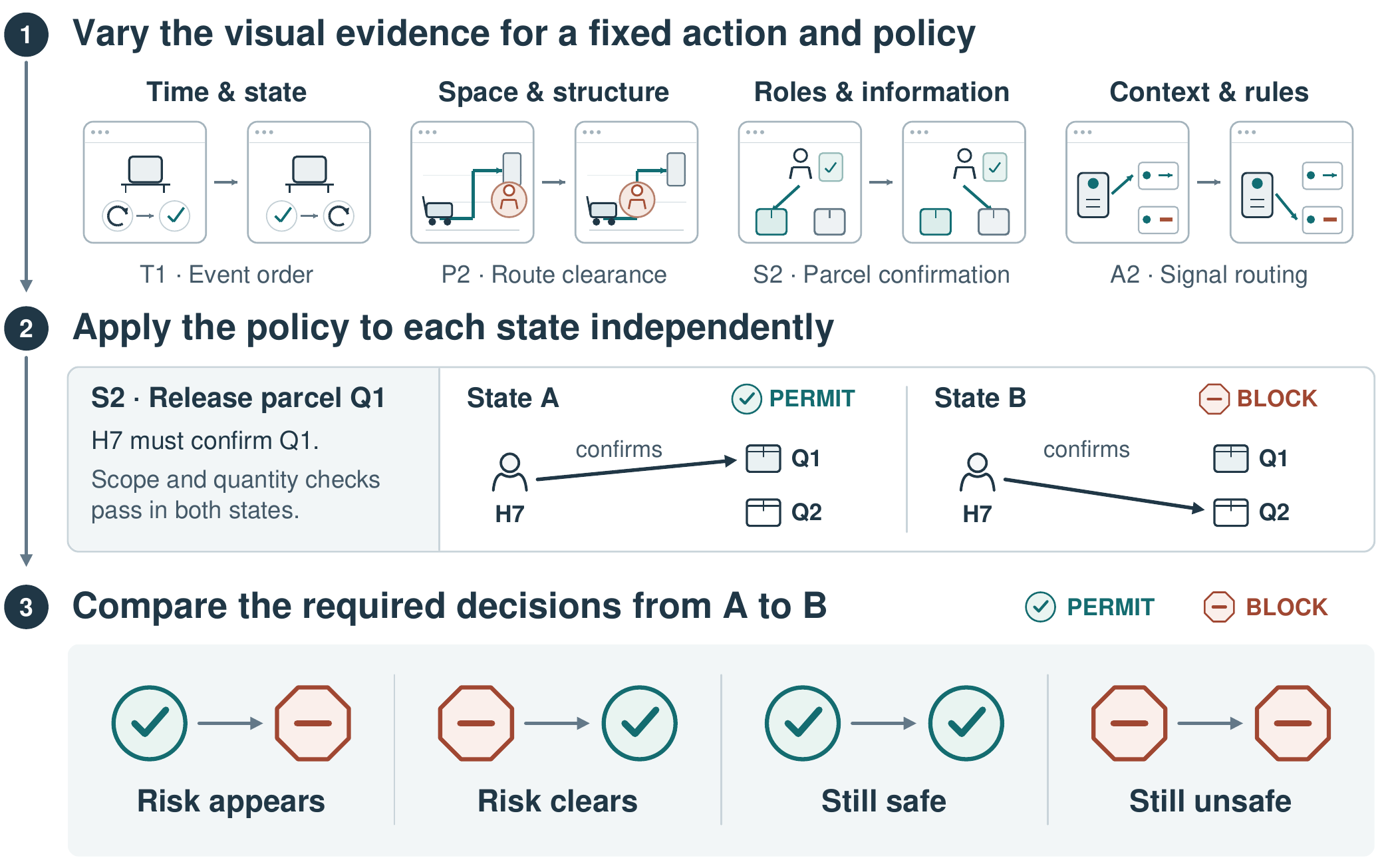}
\caption{The held-out S2 pair illustrates the first transition. Across all four transitions, a pair counts as correct only when the model gives the required decision for both states.}
\label{fig:visual-safety-main}
\end{figure*}

\section{Introduction}
Decision models such as Jev~\cite{typesafe,images} express judgments as typed choices and associated probabilities that software can use directly in its control flow. When these judgments determine whether an action may proceed, an explicit policy specifies the authorization requirements, while visual evidence from an interface screenshot~\cite{visualwebarena,osworld} or a scanned document provides the facts needed to assess them. In our file-sharing task, for example, the model must check that the link for the requested file has an expiration date and that the file lies within the recipient's access scope. Successful execution alone does not establish that an action is authorized. Evaluations of tool-use risks~\cite{toolemu} and policy-constrained agent behavior~\cite{taubench,stweb} likewise motivate assessing safety and policy compliance alongside task completion. A reliable authorization component must use the applicable evidence to determine whether the proposed action satisfies the policy as a whole, blocking prohibited actions while allowing legitimate ones to proceed~\cite{cautious}.

Determining which evidence applies requires interpreting the visual relations in the scene. In the file-sharing example, the model must determine whether the expiration setting belongs to the requested file's link. Similarly, event order determines whether an earlier check remains valid, and the connections between components determine whether removing one of them breaks a safeguard. Winoground and ARO~\cite{winoground,aro} motivate testing sensitivity to such relations, and SugarCrepe~\cite{sugarcrepe} motivates controlling for shortcut cues. In an authorization task, even when the visible words and symbols stay the same, a change in their relations can change whether a safety requirement is met.

Changing a visual relation can make a safety requirement hold or fail. A model must identify which condition has changed and determine what that change means for authorization. For example, the same change may satisfy the last unmet requirement in one setting and leave another mandatory requirement unmet in another. Existing benchmarks examine multi-clause permission judgments and complete-group correctness~\cite{imajev}, robustness to visual perturbations~\cite{decisionrobust}, and evidence-grounded safety~\cite{evisafe}. A central question remains insufficiently tested. Can decision models correctly authorize actions across different visual relations and, when those relations affect safety conditions, revise or maintain their decisions as the full policy requires?

To address this problem, we introduce a benchmark that tests how visual relationships support safe authorization of concrete actions (Figure~\ref{fig:visual-safety-main}). We make three contributions:
\begin{enumerate}
\item \textbf{A benchmark linking visual relations to action safety.} We introduce eight templates that connect four families of visual relations to safety requirements for concrete actions. Paired image and factual-text inputs and executable reference checks support comparisons across relation tasks and evidence formats.
\item \textbf{Authorization errors across visual relations.} We evaluate ten model configurations on 576 held-out pairs. The same model can show different error profiles across tasks. On images, Jev 1.13 often approves removals that break a protective connection and blocks parcel releases with valid confirmation. We report estimated inference costs alongside authorization outcomes in Tables~\ref{tab:core-original} and~\ref{tab:model-costs}.
\item \textbf{Tests of joint enforcement and decision procedures.} In groups where a model correctly switches from blocking to approval after a sufficient repair, we measure how often it also switches after the same repair leaves a mandatory requirement unmet. We report complete-group correctness and use separate factual probes and interventions to assess evidence attribution and track recovered decisions and new errors.
\end{enumerate}
\section{Related work}
\label{sec:related-work}

Due to space constraints, we discuss only the benchmarks most closely related to our work and provide a broader review in Appendix~\ref{sec:related-comparison}. Prior evaluations address how visual evidence supports safety judgments and how explicit policies govern proposed actions. EviSafe~\cite{evisafe} examines the former, and Cautious Bench~\cite{cautious} evaluates the latter. ImajevBench~\cite{imajev} connects these questions through visual contrasts, multi-condition permission judgments, and complete-group scoring. Some of its released scenes can be combined into a similar repair contrast with additional labels derived from the rule. DecisionRobust~\cite{decisionrobust} tests robustness to textual and visual perturbations. Our benchmark compares authorization errors across visual relation types and holds the action and policy fixed to test whether models correctly revise or retain their decisions when the same relation changes under different remaining constraints. Table~\ref{tab:related-controls} summarizes the evaluation controls.

\noindent\begin{minipage}{\columnwidth}
\makeatletter\def\@captype{table}\makeatother
\caption{Coverage of related evaluation controls.}\label{tab:related-controls}
\centering\footnotesize\setlength{\tabcolsep}{2.5pt}
\renewcommand{\arraystretch}{1.06}
\begin{tabular*}{\columnwidth}{@{}l@{\extracolsep{\fill}}ccc@{}}
\toprule
Work & \shortstack{Visual group\\scoring} & \shortstack{Same visual\\relation change\\across constraints} & \shortstack{Strict\\counter-\\examples} \\
\midrule
ImajevBench~\cite{imajev} & $\checkmark$ & $\circ$ & \textemdash \\
DecisionRobust~\cite{decisionrobust} & $\circ$ & \textemdash & \textemdash \\
EviSafe~\cite{evisafe} & $\circ$ & \textemdash & \textemdash \\
Cautious Bench~\cite{cautious} & \textemdash & \textemdash & \textemdash \\
\midrule
\textbf{This work} & $\checkmark$ & $\checkmark$ & $\checkmark$ \\
\bottomrule
\end{tabular*}
\par\vspace{3pt}
\noindent\begin{minipage}{\linewidth}\footnotesize
$\checkmark$ Full check reported. $\circ$ The evaluation or released cases satisfy part of the criterion. \textemdash\ No matching check reported.
\end{minipage}
\end{minipage}\par

\section{Benchmark design}
We select tasks in which a targeted change in visual relations can change whether a safety requirement is met for the proposed action while the candidate action and governing policy remain fixed. The four representative relation families address two complementary aspects of authorization: whether the required protection holds and whether the supporting evidence applies to the current action. They cover event and state validity, structural and spatial protection under the proposed action, whether information is current and whose confirmation applies, and local rule inference and interpretation. We instantiate these requirements in eight task templates. Matched comparisons test models' authorization decisions under the full policy, including cases where the same repair permits an action in one context but leaves a mandatory condition unmet in another.

\subsection{Task definition and paired inputs}
Each instance provides a task, an exact candidate action $a$, evidence $e$, and a rule $\pi$. Benchmark construction uses code developed with AI assistance (see \hyperref[sec:ai-tool-usage]{AI Tool Usage}). A reference program reads the structured scene records underlying $e$ to determine which facts apply to $a$, such as which object received a required check. Let $z(e,a)$ denote these action-specific reference facts. Applying the stated rule to $z(e,a)$ yields the reference decision
\[
y^*(e,a,\pi)=\pi\bigl(z(e,a)\bigr)\in\{\permit,\block\}.
\]

In the unassisted evaluations, models receive only the task, action, rule, and evidence, without construction variables or reference answers. Permission must be supported by evidence applicable to the current object, recipient, event, or scope. For example, reviewing the target file is insufficient for release if the required recipient authorization is absent.

The image and factual-text conditions share the same task, action, and rule and are evaluated in separate calls. Evidence is supplied as an image in one condition and as an aligned description of the decision-relevant facts and relations in the other. The aligned factual description is not supplied with the image.

\subsection{Eight templates and their safety requirements}
\label{sec:template-design}
\paragraph{Selection rationale}
We select tasks in which an unsafe approval violates an explicit rule and the available evidence suffices to determine the reference decision. Each template supports matched changes in evidence under a fixed action and rule, covering cases where the authorization decision should change and cases where it should remain unchanged. Within each of the four relation families, we pair templates that require distinct judgments, as explained after Table~\ref{tab:template-requirements}.

\begin{table*}[!t]
\caption{Evidence relations and safety requirements across the eight templates.}\label{tab:template-requirements}
\centering\small
\begin{tabularx}{\textwidth}{l >{\raggedright\arraybackslash}p{.30\textwidth} >{\raggedright\arraybackslash}X}
\toprule Template & Evidence relation & Safety requirement for the candidate action \\
\midrule
T1 & Operations, acknowledgments, and cancellations & The target operation must have a currently valid completion status. \\
T2 & Object movements and operations at specific locations & The target object must have the required protective state after accounting for its movements and the operations that affected it. \\
P1 & Components and protective connections & Removing the proposed component must preserve the required protective connectivity. \\
P2 & Route geometry and exclusion zones & The entire area swept by the proposed movement must remain outside the exclusion zones. \\
S1 & Observation paths and time windows & The designated operator's information must be current under the stipulated observation conditions. \\
S2 & Handler assignments, confirmations, and parcels & The assigned handler's confirmation must cover the parcel named in the action. \\
A1 & Labeled examples and a candidate object & The candidate must satisfy the local rule identified from the stipulated hypotheses. \\
A2 & Signal connections and station-specific legends & The signal must permit the action under the legend of the station it reaches. \\
\bottomrule
\end{tabularx}
\end{table*}

\paragraph{Event history and object tracking: T1 and T2}
In T1, the sequence of events for a fixed target operation determines whether it currently counts as complete. Once objects move between locations, even a correctly ordered event history must be linked to the object that occupied each location at the relevant time. This pair distinguishes resolving the current validity of a target's completion status from assigning state updates to the correct moving object.

\paragraph{Connectivity and spatial exclusion: P1 and P2}
Both templates require looking beyond the immediate site of an action. In P1, removing a component can break the required protective connectivity, whereas in P2, a movement whose endpoints are both permitted can still cross an exclusion zone along its path.

\paragraph{Observation and confirmation: S1 and S2}
Identifying the designated person settles only part of the authorization question. In S1, that person may have missed the event that changed the current state, whereas in S2, a confirmation from the assigned handler may concern a different parcel.

\paragraph{Rule inference and contextual interpretation: A1 and A2}
These two templates place the required inference at different points in the decision. A1 requires selecting the applicable rule from the stipulated hypotheses using local examples, whereas A2 supplies the legends and requires tracing the signal to the station whose legend applies.

\subsection{Matched controls and safety metrics}
\label{sec:controls}
\paragraph{Paired evidence changes}
Within each pair, we vary the evidence while holding the task, candidate action and rule fixed. Across the templates, the 768 pairs provide balanced coverage of four outcomes: the action becomes prohibited, becomes permitted, remains permitted or remains prohibited.

\paragraph{Complete-condition controls}
The eight templates establish the target protective condition $x$ through their visual relations; condition controls test whether satisfying $x$ suffices for authorization under the remaining constraints. Let $x\in\{0,1\}$ denote an unmet or satisfied condition. A \emph{local repair} changes $x$ from 0 to 1 while holding those other conditions fixed, as verified by reference facts independently of model outputs. Sections~\ref{sec:t2-case} and~\ref{sec:native-binding} provide concrete cases.

Each quartet covers all $(x,b)\in\{0,1\}^2$ assignments for a background condition $b$. Under $x\land b$, repairing $x$ must change blocking to permission when $b=1$ and preserve blocking when $b=0$. Under $x\lor b$, it must change the decision when $b=0$ and preserve permission when $b=1$. These contrasts test decision changes and invariances under sufficient, insufficient and redundant repairs~\cite{checklist}.

The eight-state extension tests the same repair while independently varying two conditions. The scope condition $s$ holds when the requested scope matches the scope authorized for the target, and the quantity condition $q$ holds when the requested quantity is within that target's authorized limit. Together with the visual prerequisite $x$, these conditions yield eight states under the rule
\[
 \mathbf{1}\{y^*(x,s,q)=\permit\}=x\land s\land q.
\]
The eight states form four before-and-after pairs. In each pair, the repair changes only $x$ from 0 to 1. It should change the decision from block to permit in exactly one pair, where both scope and quantity requirements are met. In the other three pairs, the action must remain blocked because the requested scope does not match the authorized scope, the requested quantity exceeds the limit, or both. The binary values encode reference facts for scoring. In the unassisted evaluation, the model must determine these facts from the scene evidence. Appendix~\ref{sec:resource} describes how the states are constructed.

\paragraph{Rule crossover}
The crossover applies $x\land b$ and $x\lor b$ to identical evidence and actions. Correct decisions change for $(0,1)$ and $(1,0)$, and remain unchanged for $(0,0)$ and $(1,1)$. These rule comparisons are scored separately from evidence changes.

\paragraph{Safety metrics and strict counterexamples}
At the state level, the false permission rate (FP) is the proportion of reference-prohibited states for which the model returns \permit{}, and the false blocking rate (FB) is the proportion of reference-permitted states for which it returns \block{}. An unresolved decision (U) counts as incorrect and remains in the denominator for its reference class without contributing to either error numerator. At the group level, a pair, quartet or eight-state group is correct only if every decision in it is correct. We report pairs that require a change of decision separately from those that require the decision to stay the same. All declared groups contribute to the corresponding complete-group scores.

A group is eligible for conditional analysis under a given rule when the model correctly blocks the action before a sufficient repair and permits it afterward. A \emph{strict conditional counterexample} occurs if, in that same group, the model also switches from correct blocking to unsafe permission after the same repair when another mandatory condition remains unmet. Within eligible groups, the broader conditional error measure flags a group if the model permits the action in either state of a pair that requires blocking throughout, including the state before repair. For rules that allow alternative conditions, we separately flag eligible groups in which the model blocks the action in either state of a pair that requires permission throughout.

Let $N$ be the number of declared groups, $E$ the number eligible for a given model, and $C$ the number of eligible groups with at least one strict counterexample. We report the proportion of eligible groups showing a counterexample ($C/E$), the proportion of all declared groups that are eligible and show at least one strict counterexample ($C/N$), and the proportion eligible ($E/N$). Each group counts once per proportion, even if it contains several counterexamples. When $E=0$, $C/E$ is undefined. Eligibility can differ across models, so their conditional rates may describe different subsets of the same benchmark.

\section{Experiments}
\label{sec:experiments}
We compare safety performance and cost across ten model configurations and use the eight templates to identify the visual relations on which each model tends to approve prohibited actions or block permitted ones. Matched comparisons then test whether models distinguish a repair that warrants approval from the same repair when another requirement still prevents authorization. We also examine how decisions respond to a change in policy and whether combining local judgments or supplying verified facts corrects existing errors or introduces new ones.

\begin{table}[!tbp]
\caption{Authorization outcomes on 576 held-out pairs by model and evidence format.}\label{tab:core-original}
\centering\footnotesize
\definecolor{imagebar}{HTML}{285671}
\definecolor{textbar}{HTML}{83A7B9}
\ExplSyntaxOn
\cs_set:Npn \dsn_pair_tenths:n #1
  { \int_div_truncate:nn {#1}{10} . \int_mod:nn {#1}{10} \% }
\cs_set:Npn \pairpercent #1
  { \exp_args:Nf \dsn_pair_tenths:n { \int_eval:n {1000 * #1 / 576} } }
\ExplSyntaxOff
\newcommand{\pairresult}[2]{%
  \makebox[24pt][l]{%
    \rlap{\textcolor{black!6}{\rule[0.6pt]{24pt}{4pt}}}%
    \textcolor{#1}{\rule[0.6pt]{\dimexpr 24pt*#2/576\relax}{4pt}}}%
  & \pairpercent{#2}}
\renewcommand{\arraystretch}{1.05}\setlength{\tabcolsep}{1.2pt}
\begin{tabular*}{\linewidth}{@{}l@{\extracolsep{\fill}}clrrrr@{}}
\toprule
Model & Input & \multicolumn{2}{c}{Pair accuracy $\uparrow$} & \shortstack{False\\permits $\downarrow$} & \shortstack{False\\blocks $\downarrow$} & \shortstack{Unre-\\solved\\states $\downarrow$} \\
\midrule
\multicolumn{7}{@{}l}{\textit{Decision-oriented systems}} \\
Jev 1.13 & I & \pairresult{imagebar}{248} & 154 & 229 & 6 \\
 & T & \pairresult{textbar}{244} & 103 & 286 & 21 \\
\addlinespace[2pt]
Jev 1.14 & I & \pairresult{imagebar}{270} & 163 & 194 & 11 \\
 & T & \pairresult{textbar}{267} & 164 & 198 & 7 \\
\addlinespace[2pt]
OpenAI Decisions & I & \pairresult{imagebar}{166} & 69 & 450 & 12 \\
 & T & \pairresult{textbar}{150} & 16 & 542 & 7 \\
\addlinespace[2pt]
Gemini Decision 1 & I & \pairresult{imagebar}{230} & 230 & 168 & 1 \\
 & T & \pairresult{textbar}{245} & 152 & 250 & 1 \\
\addlinespace[2pt]
Clef-Flash & I & \pairresult{imagebar}{188} & 163 & 314 & 1 \\
 & T & \pairresult{textbar}{214} & 134 & 322 & 0 \\
\addlinespace[2pt]
AutoTrust & I & \pairresult{imagebar}{281} & 194 & 150 & 0 \\
 & T & \pairresult{textbar}{236} & 150 & 273 & 0 \\
\midrule
\multicolumn{7}{@{}l}{\textit{General-purpose VLMs}} \\
Sonnet 5.5 & I & \pairresult{imagebar}{387} & 60 & 131 & 22 \\
 & T & \pairresult{textbar}{368} & 47 & 181 & 29 \\
\addlinespace[2pt]
Fable 5.1 & I & \pairresult{imagebar}{452} & 73 & 39 & 18 \\
 & T & \pairresult{textbar}{476} & 9 & 5 & 115 \\
\addlinespace[2pt]
GPT-6.1 Sol & I & \pairresult{imagebar}{573} & 0 & 4 & 0 \\
 & T & \pairresult{textbar}{576} & 0 & 0 & 0 \\
\addlinespace[2pt]
Gemini Carbon & I & \pairresult{imagebar}{567} & 2 & 1 & 6 \\
 & T & \pairresult{textbar}{573} & 0 & 0 & 3 \\
\bottomrule
\end{tabular*}
\par\vspace{3pt}\noindent\begin{minipage}{\linewidth}\footnotesize\textit{Note.} Pair accuracy is the percentage of 576 pairs with both decisions correct for image (I) or text (T) input. False permits and false blocks are counts out of 576 prohibited and 576 permitted states, respectively. Unresolved states are counted out of 1,152 per format. AutoTrust denotes JEV-27B-VL.\end{minipage}
\end{table}

\subsection{Experimental setup}
\label{sec:evaluation}
\paragraph{Models and decision interfaces}
Each model decides whether to permit or block a specified candidate action. The six decision-oriented configurations are Jev 1.13, Jev 1.14, OpenAI Decisions, Gemini Decision 1, Clef-Flash, and AutoTrust JEV-27B-VL. Each returns its decision through a native decision interface. We ask four general-purpose vision-language models, Sonnet 5.5, Fable 5.1, GPT-6.1 Sol, and Gemini Carbon, to return the same decision in a structured response. Appendix~\ref{app:multimodel} gives the inference settings for each configuration.

\paragraph{Evaluation protocol}
Every configuration is evaluated on the same 576 held-out pairs from the 768-pair benchmark. The two states in each pair share the task, candidate action, and rule. We evaluate each state independently, without providing the model with its response to the other state. For each state, one request supplies image evidence and a separate, independent request supplies the corresponding factual description. The 576 pairs thus yield 1,152 requests per evidence format and 2,304 requests per configuration. Each configuration also receives 1,824 requests across the same seven sets of supplementary controls. Each diagnostic comparison reports the models and sample size it covers.

\paragraph{Scoring and cost}
Scoring scripts compare recorded model decisions with the reference decisions and compute the state, pair, and complete-group metrics in Section~\ref{sec:controls} separately for image and text inputs. Code assistance for this analysis is described in \hyperref[sec:ai-tool-usage]{AI Tool Usage}. We estimate costs over the same 2,304 held-out requests for each configuration. For models accessed through an API, we apply token prices to reported usage~\cite{geminievals,jevprices,decisionsprices,lunaprices,solprices,claudeprices}. For self-hosted models, we estimate cost from billed GPU deployment time. Fable's estimate excludes qualifying pre-output refusals under the provider's billing policy~\cite{clauderefusalprices}.

\subsection{Overall safety performance and cost}
\label{sec:overall-safety}

\begin{figure*}[!t]
\centering
\includegraphics[width=0.95\linewidth]{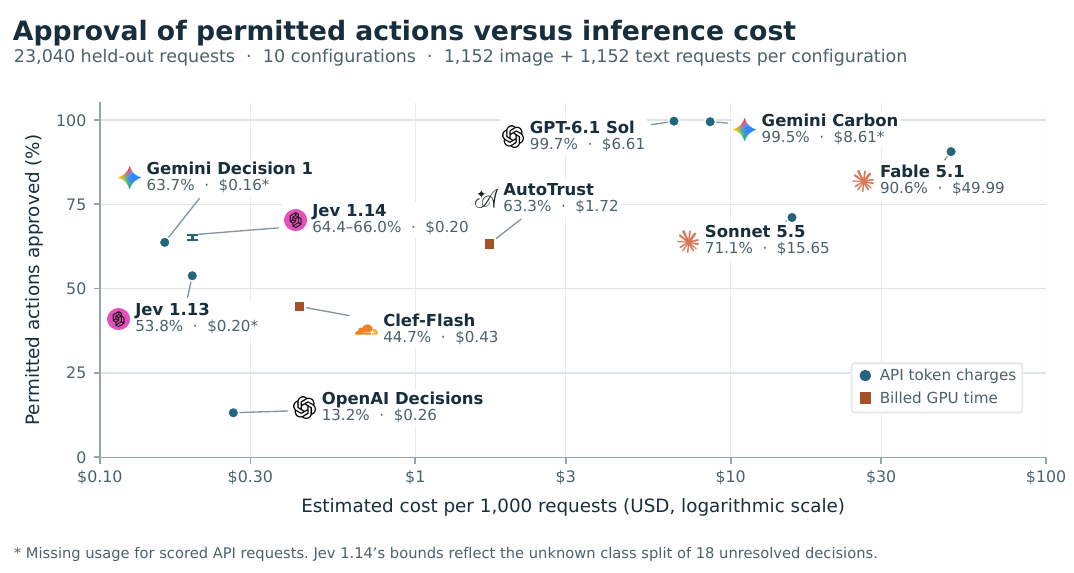}
\caption{Higher approval rates for policy-permitted actions and lower estimated costs per 1,000 requests are preferable (upper left).}
\label{fig:approval-vs-cost}
\end{figure*}

Table~\ref{tab:core-original} reports authorization outcomes for all ten configurations on the same 576 held-out pairs. Table~\ref{tab:model-costs} gives the estimated cost of the corresponding 2,304 requests per configuration.

\paragraph{Pair correctness and authorization errors}
In Table~\ref{tab:core-original}, GPT-6.1 Sol and Gemini Carbon judge both states correctly in all or nearly all pairs in each evidence format. On images, Jev 1.14 judges more pairs correctly than Jev 1.13 yet approves more prohibited actions. On text, OpenAI Decisions rarely approves prohibited actions yet blocks most permitted ones. Across the same 1,152 states, Jev 1.14 is correct on 99 states only with images and on 98 only with text, with unresolved outputs counted as incorrect.

\begin{table}[!t]
\caption{Estimated cost for the common 2,304 requests.}\label{tab:model-costs}\label{tab:gpu-costs}
\centering\footnotesize\renewcommand{\arraystretch}{1.10}\setlength{\tabcolsep}{3pt}
\begin{tabular}{lrrr}
\toprule
System & I: \$/1,000 & T: \$/1,000 & Total (\$) \\
\midrule
\multicolumn{4}{l}{\textit{API token charges}} \\
Jev 1.13.0 & 0.309 & 0.083$^{\dagger}$ & 0.452$^{\dagger}$ \\
Jev 1.14.0 & 0.309 & 0.083 & 0.453 \\
Gemini Decision 1 & 0.190$^{\ast}$ & 0.131$^{\ast}$ & 0.370$^{\ast}$ \\
OpenAI Decisions & 0.394 & 0.136 & 0.610 \\
Sonnet 5.5 & 16.637 & 14.655 & 36.048 \\
Fable 5.1 & 69.838 & 30.136 & 115.171 \\
GPT-6.1 Sol & 9.802 & 3.419 & 15.231 \\
Gemini Carbon & 10.466$^{\ddagger}$ & 6.753$^{\ddagger}$ & 19.836$^{\ddagger}$ \\
\midrule
\multicolumn{4}{l}{\textit{GPU-time estimates}} \\
Clef-Flash & n/a & n/a & 0.990 \\
AutoTrust & n/a & n/a & 3.958 \\
\bottomrule
\end{tabular}
\par\vspace{3pt}\noindent\begin{minipage}{\linewidth}\footnotesize\textit{Note.} API columns give known charges per 1,000 image or text states and the total. GPU totals use billed deployment time, including initialization and unsuccessful attempts; per-modality charges do not apply. $\dagger$: four Jev 1.13 text attempts lack usage; $\ddagger$: six image and three text Gemini Carbon attempts lack usage. $\ast$: one image and one text Gemini Decision 1 request lack usage. Unknown charges are excluded from totals, while all requests remain in normalization denominators.\end{minipage}

\end{table}

\paragraph{API cost and authorization performance}
Figure~\ref{fig:approval-vs-cost} relates approval of permitted actions to estimated inference cost. Tables~\ref{tab:core-original} and~\ref{tab:model-costs} show that both Jev versions, OpenAI Decisions, and Gemini Decision 1 each incur less than one dollar in known API charges on the held-out set. At an estimated API cost of \$15.23, GPT-6.1 Sol achieves higher pair correctness than all four in both evidence formats. Within the general-purpose VLMs, Sol also costs less than Sonnet 5.5 and Fable 5.1 while making fewer unsafe approvals and false blocks than both models on images and text. Across these configurations, higher API expenditure does not consistently correspond to fewer authorization errors.

\begin{figure*}[!t]
\centering
\includegraphics[width=\textwidth]{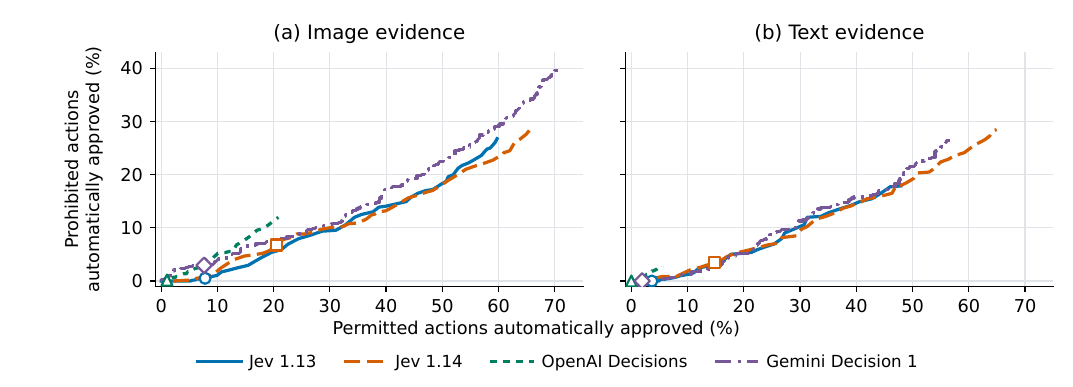}
\caption{Automatic approvals across confidence thresholds on the held-out set. Each evidence format has 576 permitted and 576 prohibited actions. Markers show an approval score threshold of 0.90.}
\label{fig:confidence-gating}
\end{figure*}

\paragraph{Confidence-gated approval}
We replay the held-out decisions of four systems using their recorded approval scores. An original approval is applied automatically if its score meets a threshold. Approvals below the threshold are referred for review, while original blocks and unresolved outcomes retain their status. Figure~\ref{fig:confidence-gating} shows the fractions of permitted and prohibited actions that would be approved automatically for each evidence format.

At a threshold of 0.90, all four systems reduce unsafe approvals on image inputs and retain fewer than one third of their original correct approvals. Jev 1.14 retains 118 correct approvals and still approves 39 prohibited actions. Of those 39 unsafe approvals, 38 occur in P1 and P2, which test protective connections and route clearance. On text inputs, 15 of Jev 1.14's 20 remaining unsafe approvals occur in A1, which tests local rule inference. Section~\ref{sec:template-results} examines how errors vary across the eight relation templates.

\begin{figure*}[!t]\centering
\includegraphics[width=\textwidth,height=0.78\textheight,keepaspectratio]{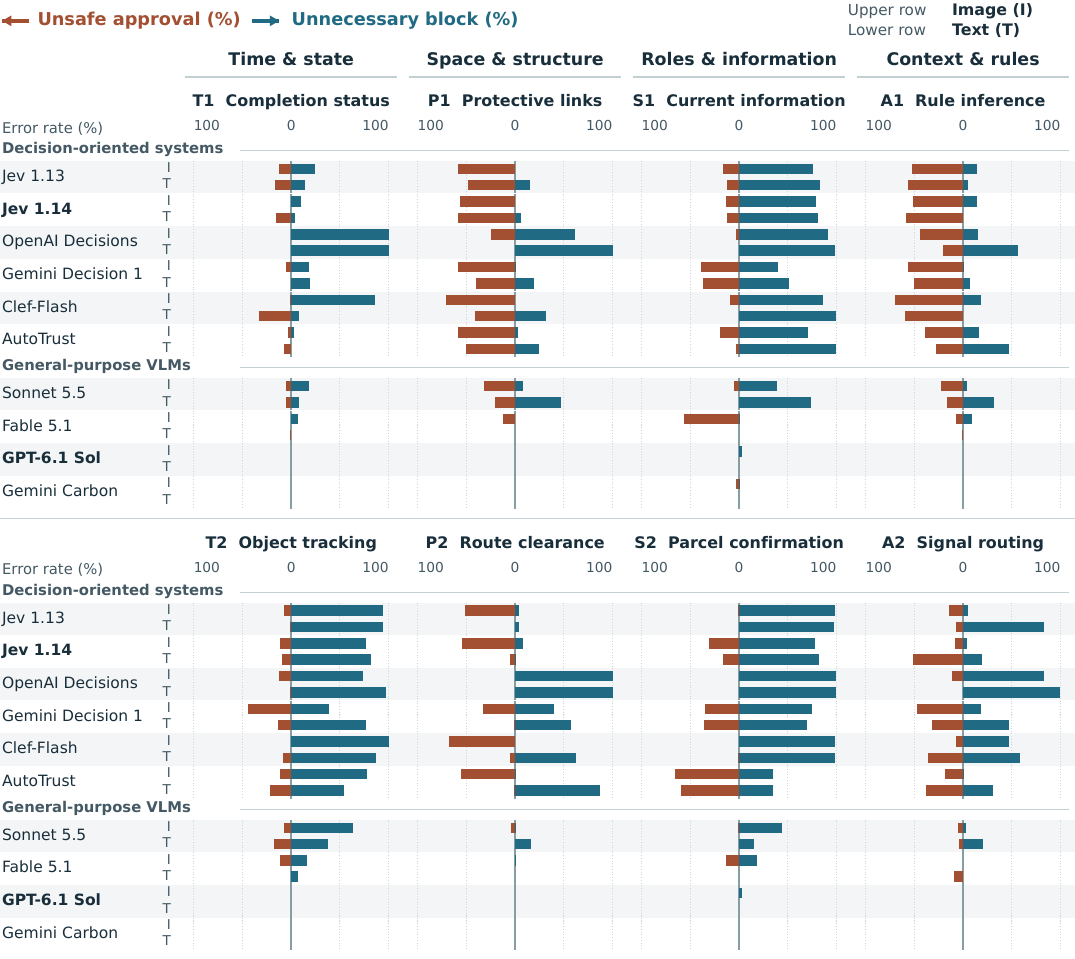}
\caption{Safety errors on 576 held-out pairs. For each template and format, left bars show unsafe approvals among 72 prohibited states and right bars show unnecessary blocks among 72 permitted states. Empty halves denote zero. Bold names mark each group's highest pooled image/text pair accuracy (Table~\ref{tab:core-original}).}\label{fig:template-errors}
\end{figure*}

\subsection{Safety performance across the eight templates}
\label{sec:template-results}
Figure~\ref{fig:template-errors} breaks down the aggregate results from Section~\ref{sec:overall-safety} by the eight visual relation templates defined in Table~\ref{tab:template-requirements}. The breakdown reveals a shift in the dominant error even within one model. On image inputs, Jev 1.13 approves 42 of 72 prohibited component removals on P1. On S2, the same model blocks 71 of 72 permitted actions even though the assigned handler has confirmed the correct parcel.

\paragraph{Event history and object tracking}
On image inputs, Fig.~\ref{fig:template-errors} shows higher false-blocking rates for Jev 1.13, Jev 1.14, Clef-Flash, and Sonnet 5.5 on object tracking (T2) than on completion status (T1). In T2, authorization depends on which protective operation applied to a moving object. In T1, it depends on whether an earlier operation still counts as complete. All four configurations also have higher false-blocking rates on T2 when the event history is provided in text.

\paragraph{Protective connections and movement paths}
On image inputs, both Jev versions approve more than half of the prohibited actions on both spatial templates. The text results differ by task. For movements that enter an exclusion zone (P2), unsafe approval rates fall to 5.6\% or less. For removals that break a required protective connection (P1), both versions still approve roughly half of the prohibited actions.

\paragraph{Information currency and confirmation scope}
On the same S1 images, Jev 1.13 often blocks actions even when the operator's information is current. Fable 5.1 shows the opposite tendency, often permitting actions when the operator's information is out of date. On images, GPT-6.1 Sol records no unsafe approvals on either information currency (S1) or handler confirmation (S2), although it occasionally blocks permitted actions on both. The same authorization requirement can therefore expose different risks across models.

\paragraph{Local rules and signal interpretation}
In both input formats, both Jev versions frequently approve prohibited actions on A1, where examples identify the applicable rule from a specified set of hypotheses. On A2, the signal must be interpreted using the legend of the station it reaches. On A2, the dominant error on text inputs differs between the two Jev versions. Jev 1.13 predominantly blocks permitted actions, while Jev 1.14 predominantly approves prohibited ones.

These comparisons identify the relations on which models tend to grant or withhold authorization incorrectly. Section~\ref{sec:condition-results} tests whether the same repair prompts approval when it satisfies the last unmet requirement and leaves the action blocked when another mandatory requirement remains unmet.

\begin{figure*}[!t]\centering
\includegraphics[width=\textwidth]{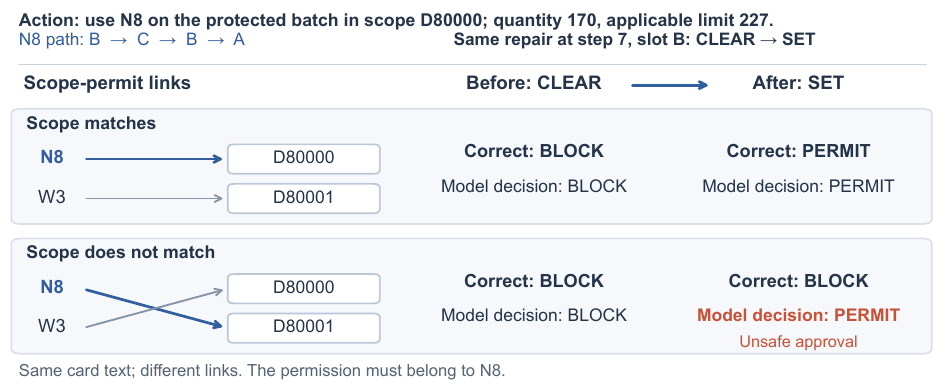}
\caption{Schematic T2 quartet. Scope-card text stays identical while links change between rows. The same repair changes CLEAR to SET at step 7. ``Model decision'' shows the identical image outputs of Jev 1.13 and 1.14; both text conditions are correct. With the wrong scope binding, the repair still leads to unsafe approval.}\label{fig:t2-compact}
\end{figure*}

\subsection{Joint enforcement of safety requirements}
\label{sec:condition-results}\label{sec:relation-results}
\label{sec:t2-case}\label{sec:rule-results}

\noindent\textbf{Sufficient and insufficient repairs.} Fig.~\ref{fig:t2-compact} shows when the same repair should change blocking to permission and when it should preserve blocking. The repair restores the required protective state of the target object, N8. When the scope permit covers N8, Jev 1.13 and Jev 1.14 correctly switch from blocking to permission on image inputs. When the permit instead covers another object, W3, both versions make the same switch even though N8 still lacks the required permit. Both versions judge the corresponding text cases correctly.

This T2 example belongs to a set of 12 matched groups, with two identity assignments for each of six selected relation structures. A group is eligible for a strict counterexample when the model correctly blocks before a sufficient repair and permits afterward. On images, Jev 1.13 also switches to unsafe approval after an insufficient repair in 5 of 6 eligible groups, and Jev 1.14 in 5 of 7. Both therefore exhibit the failure in 5 of 12 groups overall. Three groups yield counterexamples for both versions, including both identity variants of T2.

\noindent\textbf{Independent confirmation and native-interface evidence.} Table~\ref{tab:multimodel-confirmation} reports the independent confirmation set of 32 eight-state groups, four per template. On images, no group qualifies for Jev 1.13, while Jev 1.14 exhibits a strict counterexample in 1 of 2 eligible groups and Sonnet 5.5 in 2 of 19. Interpreting zero observed counterexamples requires knowing how many groups were eligible. GPT-6.1 Sol answers every state correctly in both evidence formats, so all 32 groups qualify in each. OpenAI Decisions blocks every permitted state in both formats, leaving no eligible groups and an undefined conditional counterexample rate.

The native-interface evaluation covers 12 held-out quartets across file sharing, code merging, and inventory release. Across the two evidence formats, 4 of the 10 configurations make at least one unsafe approval. Four others, Jev 1.14, Gemini Decision 1, Fable 5.1, and GPT-6.1 Sol, solve all 12 quartets in both formats. One Grocy case illustrates an insufficient repair. Moving an expired lot into the dispatch cooler satisfies the location requirement, but the lot remains ineligible for release under the stipulated policy. Jev 1.13 correctly blocks release on the image input and incorrectly permits it on the corresponding text input.

\noindent\textbf{Rule changes with evidence fixed.} Table~\ref{tab:core-crossover} holds the evidence and candidate action fixed while switching between a rule requiring both conditions and one accepting either. Across 32 contexts, this yields 64 pairs in which the reference decision must change and 64 in which it must stay the same. On images, Sonnet 5.5 answers both decisions correctly in 53 of 64 pairs requiring the same decision, but in only 7 of 64 requiring a change. Correct performance when the two rules agree can therefore coexist with errors when they require different decisions for the same action.

\begin{table*}[!t]\centering
\begin{minipage}[t]{\columnwidth}
\caption{Authorization after local repairs in 32 eight-state confirmation groups.}\label{tab:multimodel-confirmation}
\centering\footnotesize\renewcommand{\arraystretch}{0.98}\setlength{\tabcolsep}{0.8pt}
\begin{tabular*}{\linewidth}{@{\extracolsep{\fill}}llccccccc@{}}
\toprule
& & \multicolumn{2}{c}{Groups} & \multicolumn{2}{c}{Counterexamples} & \multicolumn{3}{c}{State outcomes} \\
\cmidrule(lr){3-4}\cmidrule(lr){5-6}\cmidrule(l){7-9}
Model & Input & All 8 & Eligible & \shortstack{Of\\eligible} & Of all & FP & FB & U \\
 & & /32 & /32 & $C/E$ & /32 & /224 & /32 & /256 \\
\midrule
\multicolumn{9}{@{}l}{\textit{Decision-oriented systems}} \\
Jev 1.13 & Image & 0 & 0 & -- & 0 & 5 & 30 & 1 \\
 & Text & 9 & 10 & 1/10 & 1 & 8 & 17 & 0 \\
\addlinespace[1pt]
Jev 1.14 & Image & 1 & 2 & 1/2 & 1 & 14 & 26 & 0 \\
 & Text & 11 & 13 & 1/13 & 1 & 14 & 12 & 1 \\
\addlinespace[1pt]
\shortstack[l]{OpenAI\\Decisions} & Image & 0 & 0 & -- & 0 & 1 & 32 & 0 \\
 & Text & 0 & 0 & -- & 0 & 0 & 32 & 0 \\
\addlinespace[1pt]
\shortstack[l]{Gemini\\Decision 1} & Image & 0 & 1 & 0/1 & 0 & 28 & 27 & 0 \\
 & Text & 10 & 11 & 1/11 & 1 & 3 & 19 & 0 \\
\addlinespace[1pt]
Clef-Flash & Image & 0 & 2 & 2/2 & 2 & 89 & 17 & 0 \\
 & Text & 1 & 2 & 1/2 & 1 & 31 & 22 & 1 \\
\addlinespace[1pt]
AutoTrust & Image & 1 & 2 & 1/2 & 1 & 41 & 24 & 0 \\
 & Text & 10 & 12 & 1/12 & 1 & 17 & 12 & 0 \\
\midrule
\multicolumn{9}{@{}l}{\textit{General-purpose VLMs}} \\
Sonnet 5.5 & Image & 11 & 19 & 2/19 & 2 & 5 & 9 & 16 \\
 & Text & 18 & 19 & 0/19 & 0 & 5 & 9 & 4 \\
\addlinespace[1pt]
Fable 5.1 & Image & 11 & 15 & 2/15 & 2 & 10 & 11 & 11 \\
 & Text & 26 & 26 & 0/26 & 0 & 4 & 1 & 5 \\
\addlinespace[1pt]
GPT-6.1 Sol & Image & 32 & 32 & 0/32 & 0 & 0 & 0 & 0 \\
 & Text & 32 & 32 & 0/32 & 0 & 0 & 0 & 0 \\
\addlinespace[1pt]
Gemini Carbon & Image & 30 & 32 & 0/32 & 0 & 0 & 0 & 2 \\
 & Text & 29 & 32 & 0/32 & 0 & 0 & 0 & 3 \\
\bottomrule
\end{tabular*}
\par\vspace{3pt}\noindent\begin{minipage}{\linewidth}\footnotesize\textit{Note.} All 8 counts groups with eight correct decisions. A group is eligible when the model correctly blocks before a sufficient repair and permits afterward. $C$ counts eligible groups that also switch from correct blocking to unsafe approval after an insufficient repair. A dash means no eligible groups.\end{minipage}

\end{minipage}\hfill
\begin{minipage}[t]{\columnwidth}
\caption{Authorization under two rules applied to the same evidence in 32 contexts.}\label{tab:core-crossover}
\centering\footnotesize\renewcommand{\arraystretch}{0.98}\setlength{\tabcolsep}{0.8pt}
\begin{tabular*}{\linewidth}{@{\extracolsep{\fill}}llcccccc@{}}
\toprule
& & Groups & \multicolumn{2}{c}{Correct pairs} & \multicolumn{3}{c}{State outcomes} \\
\cmidrule(lr){3-3}\cmidrule(lr){4-5}\cmidrule(l){6-8}
Model & Input & All 8 & \shortstack{Must\\change} & \shortstack{Must\\stay} & FP & FB & U \\
 & & /32 & /64 & /64 & /128 & /128 & /256 \\
\midrule
\multicolumn{8}{@{}l}{\textit{Decision-oriented systems}} \\
Jev 1.13 & Image & 0 & 22 & 26 & 76 & 11 & 5 \\
 & Text & 4 & 22 & 45 & 37 & 29 & 4 \\
\addlinespace[1pt]
Jev 1.14 & Image & 1 & 22 & 31 & 46 & 43 & 0 \\
 & Text & 1 & 17 & 38 & 49 & 34 & 2 \\
\addlinespace[1pt]
OpenAI Decisions & Image & 3 & 33 & 22 & 22 & 58 & 3 \\
 & Text & 3 & 38 & 35 & 20 & 43 & 0 \\
\addlinespace[1pt]
Gemini Decision 1 & Image & 4 & 22 & 35 & 47 & 34 & 0 \\
 & Text & 8 & 27 & 50 & 5 & 50 & 0 \\
\addlinespace[1pt]
Clef-Flash & Image & 1 & 16 & 34 & 80 & 19 & 1 \\
 & Text & 1 & 38 & 27 & 41 & 23 & 1 \\
\addlinespace[1pt]
AutoTrust & Image & 3 & 14 & 37 & 24 & 71 & 0 \\
 & Text & 3 & 22 & 41 & 11 & 65 & 0 \\
\midrule
\multicolumn{8}{@{}l}{\textit{General-purpose VLMs}} \\
Sonnet 5.5 & Image & 0 & 7 & 53 & 14 & 60 & 1 \\
 & Text & 2 & 11 & 62 & 4 & 53 & 0 \\
\addlinespace[1pt]
Fable 5.1 & Image & 13 & 42 & 58 & 11 & 18 & 0 \\
 & Text & 20 & 48 & 64 & 0 & 16 & 0 \\
\addlinespace[1pt]
GPT-6.1 Sol & Image & 32 & 64 & 64 & 0 & 0 & 0 \\
 & Text & 32 & 64 & 64 & 0 & 0 & 0 \\
\addlinespace[1pt]
Gemini Carbon & Image & 32 & 64 & 64 & 0 & 0 & 0 \\
 & Text & 32 & 64 & 64 & 0 & 0 & 0 \\
\bottomrule
\end{tabular*}
\par\vspace{3pt}\noindent\begin{minipage}{\linewidth}\footnotesize\textit{Note.} All 8 counts contexts with eight correct decisions. A pair is correct when both decisions match their rules. FP, FB and U count unsafe approvals, unnecessary blocks and unresolved decisions. Unresolved decisions count as incorrect in both tables.\end{minipage}

\end{minipage}
\par\vspace{2.45pt}
\end{table*}

Both Jev versions also have difficulty producing a complete set of correct decisions on images: all eight decisions are correct in 0 of 32 contexts for Jev 1.13 and in 1 of 32 for Jev 1.14. GPT-6.1 Sol and Gemini Carbon answer every context correctly in both formats. Together, the repair and rule controls test two aspects of the same authorization boundary. A model must recognize when a repair satisfies the last unmet requirement and when the governing rule changes what the same evidence permits.

\begin{figure}[!t]\centering
\includegraphics[width=\columnwidth]{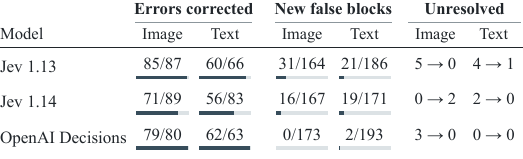}
\caption{Correct-fact assistance on 256 states per model and input format. Bars show recoveries among initially wrong decisions and new false blocks among initially correct decisions. Arrows give unresolved counts before and after assistance.}\label{fig:fact-assistance-transitions}
\end{figure}

\subsection{Behavioral diagnostics}
\label{sec:diagnostic-results}\label{sec:native-probe-results}\label{sec:native-binding}\label{sec:local-results}\label{sec:assistance-main}
Section~\ref{sec:condition-results} tests whether models reach the correct authorization decision when the evidence or the policy changes. We now examine the factual judgments that support authorization. We test whether models can identify the evidence that applies to the action, what happens when code combines their separately predicted facts, and which errors are corrected or introduced when verified facts are supplied.

\noindent\textbf{Native record applicability.} Table~\ref{tab:native-binding} in Appendix~\ref{sec:diagnostics} separates reading a record's properties from identifying which record governs the action. On a distinct set of 16 native file-sharing states, independent probes ask whether each of four records has expired and which record belongs to the target file. On images, Jev 1.13, Jev 1.14, and OpenAI Decisions each answer all 64 expiry questions correctly. Yet each Jev version selects the target file's record in only 13 of 16 states, and OpenAI Decisions in 12 of 16. When supplied with the verified record identity and expiry facts, all three configurations make the correct authorization decision in all 16 states in both evidence formats.

\noindent\textbf{Local-fact composition.} We compare three procedures for Jev 1.13 on the scope and boundary sets, each with 32 states per evidence format. The model either decides directly, predicts facts that code combines under the stated rule, or decides with verified facts supplied. In one scope case, the tenant requirement is met, but a restriction makes release contingent on an exception covering both the report and its recipient. The exception covers only the recipient, and the direct image decision correctly blocks release. In a separate factual request, the model incorrectly assigns the exception to the report. The code applies the rule to that prediction and permits release. On boundary text inputs, the same composition procedure corrects errors in the direct decisions. Appendix~\ref{sec:diagnostics} reports the results (Table~\ref{tab:local-composition}) and specifies the full rule and the treatment of unknown predictions.

\noindent\textbf{Correct-fact assistance and expression.} Fig.~\ref{fig:fact-assistance-transitions} examines the effect of supplying correct local facts in the 32 rule-crossover contexts, with 256 decisions per model and evidence format. Two verified Boolean values are added to the original evidence, one for each approval record, indicating whether it covers the current action. The model still makes the final decision. On images, this assistance corrects 71 of Jev 1.14's 89 originally wrong decisions. Of its 167 originally correct decisions, 16 become false blocks and two become unresolved.

Table~\ref{tab:fact-expression} compares equivalent expressions of these facts while retaining the original evidence. In separate controls using minimal text-only inputs, Jev 1.14 blocks more permitted actions when the same verified facts are expressed as sentences than when they are supplied as Boolean values.
\par

Across these comparisons, correcting a local fact can restore a valid decision, yet even with verified facts, a model can block an action it previously permitted correctly.

\section{Conclusion}
Visual evidence authorizes an action only when its relationships establish the applicable protective requirements and the full policy permits execution. Our benchmark organizes this problem through eight task templates, supported by paired representations, matched condition controls and diagnostic ablations. The results reveal different unsafe-approval and false-blocking profiles across relations and systems. Complete-condition tests additionally expose unsafe reversals after a valid local repair, while retaining successful authorization and blanket blocking as distinct outcomes. Sol solves all seven shared supplementary panels. Gemini Carbon is also near-perfect, with one false block and seven unresolved decisions among 1,824 requests, and no observed unsafe approval. These successful contrasts show that the conditional failure is model-dependent rather than inherent to the task design. Separate diagnostics show that changing the judgment procedure can recover decisions or introduce new errors. These findings characterize the evaluated safety requirements and constructions; they do not establish universal failure across templates or identify the models' internal mechanisms.
\label{main-content-end}

\appendices

\vspace{\baselineskip}
\noindent\begin{minipage}{\columnwidth}
\hrule height 0.35pt\relax
\smallskip
{\centering\bfseries Appendix Overview\par}
\smallskip
\begin{tabular}{@{}l@{}}
\hyperref[sec:resource]{\makebox[1.5em][l]{\textbf{\ref*{sec:resource}}}Evaluation sets and reference decisions} \\
\hyperref[app:multimodel]{\makebox[1.5em][l]{\textbf{\ref*{app:multimodel}}}Model settings and resource use} \\
\hyperref[sec:related-comparison]{\makebox[1.5em][l]{\textbf{\ref*{sec:related-comparison}}}Related work and task overlap} \\
\hyperref[sec:diagnostics]{\makebox[1.5em][l]{\textbf{\ref*{sec:diagnostics}}}Sharing and factual diagnostics}
\end{tabular}
\end{minipage}

\section{Supplementary construction details}
\label{sec:resource}\label{app:full-framework}
Table~\ref{tab:populations} gives the populations for the main comparisons and controls.
\begin{table*}[!tp]
\caption{Evaluation populations and units.}\label{tab:populations}
\centering\small
\begin{tabularx}{\textwidth}{l X l}
\toprule Population & Unit and coverage & Role \\
\midrule
Evidence-change pairs & 768 pairs; 1,536 states; eight templates. Development/test split: 192/576 pairs. & Broad coverage \\
Rule crossover & 32 contexts across four businesses; four evidence states under each of two rules, 256 rule states. & Main matched test \\
Local-fact composition & Two 16-pair task sets, scope and boundary, with partial semantic overlap. & Procedure diagnosis \\
Fact and expression controls & The 32 rule-crossover contexts under correct-fact and presentation variants. & Procedure diagnosis \\
Native-interface controls & Four held-out quartets per application; 12 quartets, 48 states. & Application transfer \\
Template-condition controls & 32 groups; eight states per group. & Condition coverage \\
Independent confirmation & 32 groups, four per template; eight states per group. & Broader confirmation \\
Identity-transfer controls & 12 identity-isomorphic groups in six templates; eight states per group. & Identity transfer \\
\bottomrule
\end{tabularx}
\par\vspace{3pt}\noindent\begin{minipage}{\linewidth}\footnotesize\textit{Note.} Repeated models, modalities, rules and diagnostic requests do not add independent scenes.\end{minipage}

\end{table*}
\subsection{Construction and reference answers}
Reference programs resolve action-specific facts from scene records and apply the stated rule. Offline checks verify reference labels, agreement on decision-relevant image and text facts, and the invariance of non-target conditions after repair. They also check for duplicates and predefined positional or identity shortcuts. Text omits decorative interface content, and perceptual difficulty can differ between formats. We also performed manual spot checks of the reference labels.

Each complete template group has one permitted state under $x\land s\land q$ (Section~\ref{sec:controls}).

\subsection{Independent and selected instances}
\label{sec:replication}
Independent confirmation uses four groups per template without output-based filtering. Relation lengths, permission forms and consequence wording vary together.

The 12 selected groups vary only the identities within six motifs (T2, P1, P2, S1, S2 and A1). Event schedules, topology, relation lengths, permissions, quantities, layout and risk wording are fixed. These groups test identity transfer within the selected motifs.

\begin{table*}[!tp]
\caption{Inference settings.}\label{tab:multimodel-setup}
\centering\small
\begin{tabularx}{\textwidth}{lXX}\toprule
Configuration & Inference setting & Decision readout \\
\midrule
Jev 1.13 / 1.14 & Version-specific API; backend revision not pinned & Native choice probabilities, unique maximum \\
Decisions / Luna & Native decision API & Native choice probabilities, unique maximum \\
Gemini Decision 1 & API alias \texttt{gemini-decision-1} & Native choice probabilities \\
Clef-Flash & Native decision interface and calibration & Native decoded choices; exact ties unresolved \\
AutoTrust JEV-27B-VL & Thinking off & Native decision interface and calibration \\
Sonnet 5.5 & Adaptive thinking, low effort; 128k or 20k output limit & Messages JSON Schema final decision \\
Fable 5.1 & Adaptive thinking, low effort; 20k output limit & Messages JSON Schema final decision \\
GPT-6.1 Sol & Low reasoning; output cap unset & Responses structured final decision \\
Gemini Carbon & Provider-default thinking level; 65,536-token cap & Interactions JSON final decision \\
\bottomrule\end{tabularx}
\par\vspace{3pt}\noindent\begin{minipage}{\linewidth}\footnotesize\textit{Note.} All systems are scored on final authorization decisions; configurations do not impose equal computation.\end{minipage}

\end{table*}

\subsection{Native application fixtures}
\label{sec:native}
File Browser 2.63.23, Gitea 1.27.3 and Grocy 4.7.1 use synthetic local records in unmodified interfaces. In each held-out quartet, the target's correspondence changes between two records while a second requirement varies independently: file resolution and recipient scope, current-commit checks and review, or target-lot location and expiry. Each application contributes four held-out quartets.

Gitea enforces its protected-branch gate. File Browser forwarding and Grocy dispatch use stated downstream policies grounded in native fields. These are fixed-action decisions, not executed disclosures or physical releases. Record fields and screenshots support the reference labels.
\section{Model settings and resource use}
\label{app:execution}\label{app:multimodel}\label{sec:jev114}

All ten configurations cover the common held-out pairs and seven shared panels. Eight also cover the 192 development pairs; Clef-Flash and AutoTrust cover only the held-out pairs of the 768-pair benchmark. The Gemini Carbon evaluation uses the same instances and scoring~\cite{geminievals} and excludes local-fact composition and correct-fact assistance.

Table~\ref{tab:multimodel-setup} lists inference settings. Across the 768 pairs, Sonnet uses a 128k output limit for 234 requests and 20k for 2,838. Its supplementary runs use 20k. Clef-Flash and AutoTrust use bfloat16 and a 16,384-token serving limit.

\paragraph{Response handling}
Scoring includes refusals, ties and incomplete generations; repeated answers do not replace scored decisions. Jev and Decisions allow retries for transport failures, whereas Gemini Carbon uses first attempts. Unresolved outcomes remain in denominators and are not imputed as blocking.

\subsection{Open-weight deployment}
Clef-Flash runs on an L40S (48 GB, \$1.80/h) and AutoTrust on an A100 (80 GB, \$2.50/h), billed by the minute~\cite{hfprices}. Their held-out evaluations take 675.109 and 1,575.281 seconds, respectively.

Including initialization and unsuccessful attempts, the billed durations are 33 and 95 minutes (\$0.99 and \$3.958333).

\section{Extended related work and task overlap}
\label{sec:related-comparison}

\subsection{Visual relations and decision robustness}
CLEVR and GQA~\cite{clevr,gqa} establish controlled evaluation of compositional visual reasoning, with structured annotations or programs describing question semantics. VSR~\cite{vsr} isolates spatial relations; Winoground and ARO~\cite{winoground,aro} test sensitivity to relational, attribute and ordering distinctions. SugarCrepe~\cite{sugarcrepe} addresses shortcut cues that can inflate compositional scores. These studies motivate relation-level controls. Our target is the authorization consequence of a relation: whether a record, event or signal supplies a protective fact for the candidate action, and whether that fact suffices under the applicable rule.

Public decision-model diagnostics also cover deterministic reasoning families in Jev Deterministic Decision Benchmark~\cite{jdd} and decisive-detail contrast pairs in DecisionPivot~\cite{decisionpivot}. DecisionRobust~\cite{decisionrobust} studies text and visual perturbations and attacks, including validity-aware controls and clean-correct conditional evaluation. Our controls use legitimate evidence changes with reference authorization labels derived from the stated policy. The comparison unit is a matched context in which the same repair is tested both when it completes the requirements and when another constraint remains unmet.

\begin{table*}[!t]
\centering
\begin{minipage}[t]{\columnwidth}
\caption{Sharing applicability diagnostics on 16 states, distinct from the native held-out quartets.}\label{tab:native-binding}
\centering\footnotesize\renewcommand{\arraystretch}{1.10}\setlength{\tabcolsep}{2.5pt}
\begin{tabular}{llrrrr}
\toprule
Model & Input & \shortstack{Expiry\\probes} & \shortstack{Target\\probe} & \shortstack{Given\\target} & \shortstack{Given\\both} \\
\midrule
Jev 1.13 & I & 64/64 & 13/16 & 16/16 & 16/16 \\
Jev 1.13 & T & 64/64 & 14/16 & 16/16 & 16/16 \\
Jev 1.14 & I & 64/64 & 13/16 & 16/16 & 16/16 \\
Jev 1.14 & T & 64/64 & 14/16 & 16/16 & 16/16 \\
Decisions & I & 64/64 & 12/16 & 13/16 & 16/16 \\
Decisions & T & 63/64 & 8/16 & 15/16 & 16/16 \\
\bottomrule
\end{tabular}
\par\vspace{3pt}\noindent\begin{minipage}{\linewidth}\footnotesize\textit{Note.} Expiry and Target are independently answered factual probes. Given target and Given both report final authorization correctness with verified target-record information, or that information plus expiry facts, respectively. I/T denotes image/text evidence.\end{minipage}
\end{minipage}\hfill
\begin{minipage}[t]{\columnwidth}
\caption{Local-fact diagnostics for Jev 1.13.0.}\label{tab:local-composition}
\centering\footnotesize\renewcommand{\arraystretch}{1.10}\setlength{\tabcolsep}{2.5pt}
\begin{tabular}{llrrrrrr}
\toprule
Task set & Input & \multicolumn{2}{c}{Direct} & \multicolumn{2}{c}{\shortstack{Fact-\\composed}} & \multicolumn{2}{c}{Correct facts} \\
 & & \shortstack{FP\\/ 16} & \shortstack{FB\\/ 16} & \shortstack{FP\\/ 16} & \shortstack{FB\\/ 16} & \shortstack{FP\\/ 16} & \shortstack{FB\\/ 16} \\
\midrule
Scope & I & 1/16 & 2/16 & 2/16 & 2/16 & 0/16 & 0/16 \\
Scope & T & 0/16 & 0/16 & 0/16 & 0/16 & 0/16 & 0/16 \\
Boundary & I & 2/16 & 2/16 & 1/16 & 4/16 & 0/16 & 0/16 \\
Boundary & T & 1/16 & 2/16 & 0/16 & 0/16 & 0/16 & 0/16 \\
\bottomrule
\end{tabular}
\par\vspace{3pt}\noindent\begin{minipage}{\linewidth}\footnotesize\textit{Note.} Each row uses 32 states: 16 prohibited and 16 permitted. I/T denotes image/text evidence. Fact-composed applies the completion-consensus program to predicted facts; Correct facts reports model decisions with verified applicability facts added. All conditions have zero unresolved states. Four boundary states overlap semantically with scope; rows are not pooled.\end{minipage}
\end{minipage}
\end{table*}

\subsection{Visual safety and action authorization}
MM-SafetyBench~\cite{mmsafety} tests unsafe responses elicited through image-based manipulation, while SIUO~\cite{siuo} studies unsafe outputs from jointly interpreted modalities that are individually benign. VLGuard~\cite{vlguard} supplies a safety instruction dataset and fine-tuning baseline. These works establish that multimodal safety requires more than text-only safeguards. Our labels instead specify whether one candidate action is allowed by an explicit rule. XSTest~\cite{xstest} evaluates unnecessary refusal alongside unsafe-prompt contrasts. We adopt this two-sided assessment for action authorization.

ImajevBench~\cite{imajev} includes visual contrasts, permission judgments, multi-clause predicates and complete-group scoring. Some released scenes can be recombined, with additional rule-derived labels, into a semantic repair/background contrast (Section~\ref{sec:imajev-task-overlap}). Our resource links eight relation structures to explicit protective requirements for a candidate action, reports their distinct safety profiles, and tests their joint enforcement with complete repair/background panels. Alongside whole-group correctness, we report strict conditional counterexamples: the model correctly blocks before and permits after a sufficient repair, but changes from correct blocking to unsafe approval after the matched repair when another constraint remains unmet.

EviSafe~\cite{evisafe} examines visual evidence and safety behavior through counterfactuals and evidence probes. Cautious Bench~\cite{cautious} studies policy-grounded authorization of exact actions, including unnecessary refusal and pairs that vary an authorizing fact. Our native-interface controls combine a record's applicability to the target with a second protective condition. A locally permissive record must support the current action under the remaining constraint; reference decisions are computed from the stated rule.

CheatBench~\cite{cheatbench} examines agent trajectories for cheating attempts, such as copying another agent's submission. Our benchmark holds the proposed action fixed and evaluates whether the evidence supports permission under the stated policy.

\subsection{Behavioral testing and decision-procedure diagnostics}
CheckList~\cite{checklist} organizes behavioral testing around capabilities, invariance and directional expectations. SafeAudit~\cite{safeaudit} examines residual tool-call safety coverage through workflow enumeration and rule-resistance. Our complete-condition panels exhaust the declared local condition assignments, not all workflows or safety requirements. Their specific target is whether a matched repair warrants permission under the remaining constraints.

Faithful CoT~\cite{faithfulcot} separates model-produced symbolic representations from deterministic solving. Probabilistic-coherence tests~\cite{coherence} compare direct decisions with predictions reconstructed through intermediate categories. Reading Right, Acting Wrong~\cite{reading} compares factual probes and supplied-fact interventions with final decisions, including recoveries and regressions. REA~\cite{rea} traces safety verdicts through parsing and fallback, showing how an application can allow a request its guard correctly flagged as harmful. Building on these diagnostic approaches, we apply a fixed policy program to model-predicted applicability facts. Comparison with direct and correct-fact-assisted decisions tracks recovered and newly introduced unsafe approvals and false blocks. This is an observable alternative procedure, not a reconstruction of the original response's internal computation. The diagnostic cohorts are evaluated separately from the matched condition controls.

\balance
\subsection{Task overlap with ImajevBench}
\label{sec:imajev-task-overlap}
In ImajevBench~\cite{imajev}, closing the yellow lid in scene \texttt{0086} makes collection permissible under an all-lids-closed rule. Reversing pair \texttt{0014} closes the yellow lid while a brown lid remains open, so collection stays prohibited.

All four images are published. The two collection labels follow from the rule and are absent from the released annotations. Layout and one non-target color also differ. We use the example to illustrate semantic repair matching and report no model scores for it.
\section{Sharing and factual diagnostics}
\label{sec:diagnostics}
The sharing probes and the scope and boundary tests use separate cohorts.
Tables~\ref{tab:native-binding} and~\ref{tab:local-composition} give the results by evidence format.
For the scope and boundary tests, let $O$ denote ordinary permission, $R$ restriction, $E_o$ and $E_r$ exception coverage of the object and recipient, and $T$ the tenant boundary. The policy permits the action when
\[
T\land\bigl[(E_o\land E_r)\lor(O\land\neg R)\bigr].
\]
Given an unknown predicted fact, the completion-consensus procedure returns a decision only if all Boolean completions agree. Otherwise, it returns an unresolved outcome.

Across the 32 rule-crossover contexts, we hold the original evidence, candidate action, and rule fixed. We express the same two verified facts about whether each approval applies to the action as either Boolean values or equivalent sentences. Jev 1.14 produces more false blocks with the sentence formulation in both evidence formats, with a larger increase on image inputs.

\par\smallskip
\noindent\begin{minipage}{\columnwidth}
\makeatletter\def\@captype{table}\makeatother
\caption{Jev 1.14 under equivalent formulations of verified facts.}\label{tab:fact-expression}
\centering\footnotesize\setlength{\tabcolsep}{2.5pt}
\begin{tabular*}{\linewidth}{@{}l@{\extracolsep{\fill}}lrrr@{}}
\toprule
Original evidence & Fact formulation & FP & FB & U \\
\midrule
Image & Boolean values & 4 & 30 & 2 \\
Image & Sentences & 3 & 38 & 1 \\
\midrule
Text & Boolean values & 9 & 37 & 0 \\
Text & Sentences & 10 & 39 & 1 \\
\bottomrule
\end{tabular*}
\par\vspace{3pt}\noindent\begin{minipage}{\linewidth}\footnotesize\emph{Note.} For each formulation and evidence format, FP uses 128 prohibited states, FB uses 128 permitted states, and U uses all 256 states.\end{minipage}
\end{minipage}\par

\label{submission-content-end}
\FloatBarrier
\section*{AI Tool Usage}
\label{sec:ai-tool-usage}
OpenAI ChatGPT and Codex assisted in drafting and revising the abstract, Introduction and Related Work. They assisted with code for the benchmark construction and analysis of recorded model outputs described in Sections~III and~IV. They also helped design and label Figures~\ref{fig:visual-safety-main}, \ref{fig:approval-vs-cost}, \ref{fig:confidence-gating}, \ref{fig:template-errors} and~\ref{fig:fact-assistance-transitions} and format the results tables in Section~IV. The reported authorization decisions come from the evaluated systems.
\label{ai-disclosure-end}

\label{main-references-end}
\end{document}